\documentclass[journal,letterpaper]{IEEEtran}
\usepackage[T1]{fontenc}
\usepackage{amsmath,amssymb}
\usepackage{booktabs}
\usepackage{cite}
\usepackage{etoolbox}
\usepackage{graphicx}
\usepackage[hidelinks]{hyperref}
\usepackage{url}

\newcommand{\setheadinghyphen}[1]{%
  \begingroup
  \def\headinghyphen{-}%
  \edef\applyheadingpatch{\endgroup
    \noexpand\patchcmd{\noexpand#1}{\headinghyphen\headinghyphen\headinghyphen}{\noexpand\space\headinghyphen\noexpand\space}{}{}%
  }%
  \applyheadingpatch
}
\setheadinghyphen{\abstract}
\setheadinghyphen{\IEEEkeywords}
\newcommand{\pagerangedash}[1]{-}

\hypersetup{
  pdftitle={A Benchmark for Compact Aerial Face Recognition Across Acquisition Days},
  pdfauthor={Athanasios Angelakis and Marta Gomez-Barrero},
  pdfkeywords={Aerial face recognition, ZACH-ViT, hZACH-ViT, biometric identification, biometric verification, compact encoders, edge computing, performance evaluation}
}

\AtBeginDocument{\lefthyphenmin=2\relax\righthyphenmin=3\relax}
\begin{document}
\bstctlcite{IEEEtranControl}

\title{A Benchmark for Compact Aerial Face Recognition Across Acquisition Days}

\author{Athanasios Angelakis\textsuperscript{1,2} and Marta Gomez-Barrero\textsuperscript{1}%
\thanks{\textsuperscript{1} BioML Lab, Research Institute CODE, University of the Bundeswehr Munich, Neubiberg, Germany.}%
\thanks{\textsuperscript{2} Amsterdam UMC, University of Amsterdam, Amsterdam, the Netherlands (e-mail: athanasios.angelakis@unibw.de).}}

\maketitle

\begin{abstract}
We investigate how well compact models recognize faces recorded from unmanned aerial vehicles on different days. We introduce a benchmark with fixed training, calibration, and test sets on P-DESTRE and evaluate the transfer of verification thresholds to DroneFace. We compare ZACH-ViT and its geometric extension, hZACH-ViT, with compact multiple-instance learning models and models developed for face recognition. We trained ZACH-Linear, originally developed for low-data medical imaging, and a scaled MobileFaceNet on the same aerial face crops. With approximately 0.25 million parameters each, the two models achieved similar mean cross-day Rank-1 rates on P-DESTRE (2.38\% and 2.26\%, respectively, compared with 1.25\% for uniform random ranking). Both models remained below 4\% Rank-1 when enrollment and probe images came from separate recordings on the same day. At a calibration target of 1\% false match rate (FMR), fine-tuning the released EdgeFace-XXS model reduced the false non-match rate (FNMR) on P-DESTRE but lowered Rank-1 on DroneFace. On a Xeon CPU, ZACH-Linear required one fifth of the storage of EdgeFace-XXS and had lower median latency from crop decoding through gallery search, with similar 95th-percentile latency. Rank-1 varied more across EdgeFace-XXS training regimes than between the two smaller models.
\end{abstract}


\section{Introduction}
\IEEEPARstart{F}{ace} recognition from aerial imagery is inherently constrained by both the visual information available within the cropped region and the computational resources allocated for processing. A face captured from altitude or distance may occupy only a minimal region of the frame~\cite{nguyen2026aerialsurvey}. While resizing standardizes input dimensions, the native crop ultimately dictates the available facial details. Furthermore, deploying such models on unmanned aerial vehicles (UAVs) requires strict adherence to compute and storage budgets. Consequently, a central question is how effectively a compact encoder can learn from a limited labeled training set, and the extent to which its architectural size influences performance once a probe must be decoded, resized, encoded, and compared with the gallery.

To evaluate recognition across varying acquisition days, we construct a frozen face-crop protocol leveraging the persistent identity annotations in P-DESTRE~\cite{kumar2021pdestre}. The training, calibration, and test sets are strictly disjoint in both subjects and recordings. In our primary evaluation, gallery and probe images are sourced from different days. Furthermore, we investigate how recognition performance shifts when subjects are enrolled using images from the same day as the probe recordings. Identification is measured by the rank of the mated reference within the gallery, while verification assesses error rates when thresholds selected on P-DESTRE calibration are applied to both the cross-day test and the DroneFace dataset, which represents a distinct capture setup~\cite{hsu2017droneface}.

We developed ZACH-ViT for medical imaging tasks with limited labeled data~\cite{angelakis2026zachvit}. Here we ask whether the same compact backbone can learn identity information from a small aerial cohort. Can ZACH-Linear, the linear variant of ZACH-ViT, achieve recognition rates comparable to those of a model designed specifically for faces when both learn from the same aerial images? To ensure a fair comparison, we scale MobileFaceNet to within 80 trainable parameters of ZACH-Linear, standardize both to 64-dimensional embeddings, and train them from random initialization. A secondary focus concerns the impact of supervision. By holding the EdgeFace-XXS architecture fixed, we compare its released weights against weights learned entirely from aerial crops, as well as released weights further fine-tuned on those crops. Evaluating each variant on DroneFace allows us to determine whether performance gains on P-DESTRE generalize to a different acquisition setting. We also use \mbox{hZACH-ViT} to examine whether changing the geometry of the training head affects recognition with the same backbone. The broader benchmark encompasses two compact multiple-instance learning models~\cite{angelakis2026lowdata} and four pretrained face recognition models, including EdgeFace-XXS.

\subsection{Aerial and Low-Resolution Biometric Recognition}
Aerial datasets available in the literature cover diverse tasks and acquisition conditions. UAV-Human includes person re-identification, pose estimation, and action recognition~\cite{li2021uavhuman}. P-DESTRE provides persistent pedestrian identities across recording days~\cite{kumar2021pdestre}. DroneSURF provides faces from UAV flights~\cite{kalra2019dronesurf}, whereas DroneFace varies camera distance and height~\cite{hsu2017droneface}. IJB-S and TinyFace address surveillance and low-resolution recognition~\cite{kalka2018ijbs,cheng2019lowres}. On the BRIAR dataset, both distance and resolution were shown to predict multimodal recognition performance~\cite{bolme2024briar}.

Among the compact systems reviewed by Nguyen et al.~\cite{nguyen2026aerialsurvey}, AerialFace employs a pruned MobileFaceNet comprising 1.1 million parameters deployed on a Jetson TX2~\cite{ou2024aerialface}. We could not verify a public AerialFace checkpoint for inclusion in Table~\ref{tab:recognition}. We instead evaluate EfficientFaceV2S~\cite{alansari2025efficientface} and compare our scaled MobileFaceNet directly with ZACH-Linear on identical crops, bypassing the AerialFace enhancement pipeline.

\subsection{Compact Encoders and Training Regimes}
Compact face recognition models achieve efficiency through varied design choices. MobileFaceNets utilize depthwise bottlenecks~\cite{chen2018mobilefacenets}. EdgeFace and FaceLiVTv2 combine local processing with attention~\cite{george2024edgeface,setyawan2026facelivt}. Bridge distillation evaluated a 0.21M-parameter student for low-resolution faces~\cite{ge2020bridgedistillation}. AdaFace adjusts margins by estimated quality, serving as a larger released reference~\cite{kim2022adaface}. Checkpoint comparisons inherently reflect differences in training corpora, losses, and architectures.

Recent work adapts foundation models (e.g., DINOv2, CLIP) for limited-label face verification~\cite{chettaoui2025froundation}, or uses low-rank adapters~\cite{narayan2025petalface}. We examine how full-encoder fine-tuning on P-DESTRE affects DroneFace transfer.

ZACH-ViT was initially studied in low-data medical imaging~\cite{angelakis2026zachvit} and under adversarial perturbations~\cite{angelakis2026robustness}. Its geometric extension, \mbox{hZACH-ViT}, replaces the linear classifier with learned class prototypes~\cite{angelakis2026hzachvit}. Its hyperbolic variants use the Poincar\'{e} or Klein model. Consistent with our NeurReps study~\cite{angelakis2026curvature}, we evaluate Poincar\'{e} and spherical heads alongside a Euclidean baseline, using both a common comparator and native distances. Prior biometric applications include iris presentation attack detection~\cite{angelakis2026irispad} and biometric recognition from ECG morphology heatmaps~\cite{angelakis2026ecg}.

\subsection{Workload-Specific Efficiency}
Batching and data movement heavily influence inference costs~\cite{reddi2020mlperf,banbury2021tiny}. While qZACH-ViT examined INT8 deployment~\cite{angelakis2026qzachvit}, we measure FP32 latency spanning the entire crop-to-gallery-search pipeline, alongside encoder throughput with preloaded inputs.

\subsection{Organization of the Study}
Section~\ref{sec:protocol} details the data, training, threshold selection, and runtime measurements. Section~\ref{sec:results} compares encoders across budgets, examines threshold transfer, fine-tuning, native face size, and same-day enrollment, and reports computational costs. Section~\ref{sec:discussion} discusses implications and limitations. The appendix specifies the MobileFaceNet-0.25M architecture and software environments.

\section{Experimental Protocol}
\label{sec:protocol}

\subsection{P-DESTRE Face Protocol}
P-DESTRE provides person boxes and identity labels for pedestrian tracking in UAV videos~\cite{kumar2021pdestre}. We aligned annotations to decoded frames using two reference crops per recording. Both crops had to support the same offset, with pixel correlation of at least 0.97 and mean absolute error at most 0.90 times that of the alternative offset. The offset was $-1$ frame in 50 recordings and zero in 25. We sampled every 30th annotated frame, retaining consistent labels and excluding four conflicting identities.

Within each person box, YuNet 2023mar~\cite{wu2023yunet} used a non-maximum suppression threshold of 0.30 for intersection over union (IoU). We required one face with confidence $\geq 0.75$, sides $\geq 16$ pixels, and a center within the upper 30\% and central 70\% of the person box. The shorter side was measured before adding a 15\% margin for the lossless RGB crop.

Of 41,503 targets, 13,723 yielded crops (33.07\%). Failures comprised zero/multiple detections (24,438), off-head locations (1,939), insufficient size (1,268), and missing frames (135). We removed both crops in each of 91 same-frame pairs with different identities and face-box IoU $\geq 0.50$. Manual review of 216 sampled crops and the proposed gallery yielded 16 further exclusions. Of 13,525 remaining candidates, 6,072 entered the protocol.

\begin{table}[t]
\caption{Subjects and samples by subset. Each sample is one face crop. Gallery and probe subjects coincide in primary evaluations.}
\label{tab:protocol}
\centering
\small
\setlength{\tabcolsep}{4.1pt}
\resizebox{\columnwidth}{!}{%
\begin{tabular}{@{}llrr@{}}
\toprule
Subset & Capture date & Subjects & Samples \\
\midrule
P-DESTRE training & Six days\(^*\) & 82 & 1,868 \\
P-DESTRE calibration gallery & 8 Nov. & 30 & 30 \\
P-DESTRE calibration probes & 14 Nov. & 30 & 799 \\
P-DESTRE test gallery & 12 Nov. & 80 & 80 \\
P-DESTRE test probes & 13 Nov. & 80 & 3,295 \\
\midrule
DroneFace gallery & Provided portraits & 11 & 11 \\
DroneFace probes & Controlled views & 11 & 1,364 \\
\bottomrule
\end{tabular}}
\par\smallskip
\parbox{\columnwidth}{\footnotesize\(^*\) 10 and 18 July, 20, 22 and 23 October, and 11 November 2019.}
\end{table}

Training, calibration, and test subjects were disjoint. The five P-DESTRE subsets in Table~\ref{tab:protocol} used distinct dates, recordings, and source frames. Evaluation subjects required at least three gallery-date crops, including one reviewed candidate, and five probe-date crops. We prioritized subjects outside the training pool and, for calibration, those also outside the eligible test pool. We broke ties by SHA-256 ordering with seed 7. We selected one reviewed gallery crop per subject by detector confidence, then native face size, and visually checked enrollment. Remaining subjects needed at least five training-date crops to enter the training set.

For the same-day control, we formed a second gallery from the 13 November recordings. At each step we selected the recording covering the most subjects still missing from the gallery, breaking ties by recording name in lexicographic order. Six recordings covered all 80 subjects. For each subject we selected the crop with the highest detector confidence. We broke ties by the larger minimum box dimension, then by ascending SHA-256 digest. We visually checked the 12 November gallery and selected the 13 November gallery automatically without visual review. The remaining 18 recordings supplied 2,310 probes from 78 subjects. We compared each probe with both galleries in the same subject order, yielding 2,310 mated and 182,490 non-mated comparisons per condition.

\subsection{External DroneFace Evaluation}
DroneFace provides images at controlled camera heights and distances~\cite{hsu2017droneface}. We enrolled one YuNet crop of a frontal GoPro portrait per subject and used all 1,364 supplied frontal probes (124 per subject). Distances range from 2 to 17~m and camera heights are 1.5, 3, 4, and 5~m. We used DroneFace only for testing. We used only P-DESTRE to train and fine-tune models, select checkpoints, and calibrate thresholds. The released models had previously been trained on external face data.

\subsection{Encoders and Training Heads}
ZACH-ViT and hZACH-ViT configurations share a 248,192-parameter encoder producing 64-dimensional embeddings~\cite{angelakis2026zachvit}. The encoder maps nonoverlapping $16 \times 16$ RGB patches to width 128 via linear projection and ReLU. Two pre-normalized residual attention blocks use eight heads each (output widths 128 and 64, key dimensions 16 and 8). A linear residual projection handles width changes. Global mean pooling precedes two ReLU layers (widths 128 and 64). Training applies 0.1 dropout in attention blocks and the embedding MLP. At inference, position-independent attention and mean pooling render the embedding invariant to patch-token order~\cite{vaswani2017attention,dosovitskiy2021vit,angelakis2026lowdata}.

While the encoder architecture and initialization remained fixed per seed, we varied the training head. ZACH-Linear employs a standard linear classifier. Prototype heads compute the class-$k$ logit as $-\gamma d(\phi(z),\phi(w_k))$, where $w_k$ is a learned prototype, $\gamma$ a learned positive scale, $z$ the feature, $\phi$ the map, and $d$ the distance. ZACH-EuclideanProto uses the identity map and Euclidean distance. The hZACH-Poincar\'{e} head applies the exponential map at the origin and hyperbolic distance in the Poincar\'{e} ball. The hZACH-Spherical head normalizes features and prototypes to the unit sphere, using angular distance. Both curved heads use curvature magnitude 1. Final recognition compares enrolled and probe embeddings.

Patch-ABMIL and Compact-TransMIL explore alternative patch aggregation~\cite{angelakis2026lowdata}. Both process nonoverlapping $14 \times 14$ patches, produce 128-dimensional embeddings, and employ a linear identity classifier. Patch-ABMIL applies a shared linear projection followed by attention-weighted pooling~\cite{ilse2018abmil}. Compact-TransMIL models patch interactions via two four-head residual attention blocks, followed by mean pooling and a linear embedding layer with ReLU~\cite{shao2021transmil}.

To obtain a convolutional baseline with a comparable parameter count, we scaled the MobileFaceNets layout~\cite{chen2018mobilefacenets}. MobileFaceNet-0.25M produces a 64-dimensional embedding with 248,112 trainable encoder parameters (Appendix~\ref{app:mobilefacenet}).

\subsection{Training Conditions and Checkpoint Selection}
We trained the six compact configurations from scratch at $224 \times 224$, using random initialization without pretrained weights. Inputs were bilinearly resized (with antialiasing) and scaled to $[0,1]$. Training used multiclass cross-entropy, Adam (learning rate $10^{-4}$, $\beta_1=0.9$, $\beta_2=0.999$, $\epsilon=10^{-8}$, zero weight decay), and batch size 16. Each of five seeds (3, 5, 7, 11, 13) ran for 97 epochs. Checkpoints within 23-, 47-, and 97-epoch budgets were selected by maximizing cosine Rank-1 on P-DESTRE calibration, then mean reciprocal rank, resolving ties by earliest epoch.

To benchmark face-specific models, we evaluated released weights of EdgeFace-XXS~\cite{george2024edgeface}, FaceLiVTv2-XS~\cite{setyawan2026facelivt}, CVLFace AdaFace-IR101~\cite{kim2022adaface,cvlface}, and EfficientFaceV2S~\cite{alansari2025efficientface}. Each received $112 \times 112$ RGB input scaled to $[-1,1]$ (PyTorch) or transformed via $(\mathrm{RGB}-127.5)/128$ (TensorFlow 2.15.1 for EfficientFaceV2S). For EfficientFaceV2S, we converted the 512-dimensional embeddings to FP32 before normalization.

For the 112-pixel comparison, we trained ZACH-Linear, MobileFaceNet-0.25M, and EdgeFace-XXS from random initialization. All received identical crops scaled to $[-1,1]$ in the same order per seed and epoch, using the same optimizer, loss, and Glorot-initialized linear identity heads. EdgeFace-XXS has 1,244,744 encoder parameters and a 512-dimensional embedding.

We also fine-tuned the full released EdgeFace-XXS encoder with a newly initialized identity classifier per seed, retaining the crops, optimizer, budgets, selection rules, and EdgeFace wrapper. The \texttt{timm} version differed between training regimes (Table~\ref{tab:environments} in the appendix).

\subsection{Biometric Performance Evaluation}
\label{sec:metrics}
We conducted an offline technology evaluation on prepared face crops under the providers' terms. We report trial counts and error rates using the performance framework of ISO/IEC 19795-1:2021~\cite{iso19795}. We report error rates for successfully prepared crops. We enroll one reference per gallery image and $\ell_2$-normalize each embedding $z$ to $\widehat z$. For probe $q$ and gallery image $g$, the primary comparison score is
\begin{equation}
s(q,g)=-\lVert \widehat z(q)-\widehat z(g)\rVert_2^2 .
\label{eq:similarity}
\end{equation}
Each probe has one gallery reference from the same subject. This forms the mated comparison. Comparisons with all other references are non-mated. P-DESTRE calibration has 799 mated and 23,171 non-mated comparisons. The corresponding counts are 3,295 and 260,305 for the P-DESTRE test set and 1,364 and 13,640 for DroneFace.

For closed-set identification, Rank-1 and Rank-5 give the fractions of probes whose mated reference appears in the first one or five results, respectively. Score ties preserve the frozen gallery order. Uniform random ranking gives an expected Rank-1 of 1.25\% on P-DESTRE (80 references) and 9.09\% on DroneFace (11 references). Following the TinyFace convention~\cite{cheng2019lowres}, we compute mean average precision (mAP) by averaging the trapezoidal average precision over probes. With one mated reference at rank $r$, its value per probe is 1 for $r=1$ and $1/(2r)$ for $r>1$.

The false match rate (FMR) is the proportion of non-mated comparisons incorrectly accepted. The false non-match rate (FNMR) is the proportion of mated comparisons incorrectly rejected. We report the equal error rate (EER) and FNMR at FMR limits of 0.1\%, 1\%, and 10\%. For threshold transfer, we minimized FNMR among attainable calibration thresholds satisfying each FMR limit, breaking ties by lower FMR and then higher threshold. We applied each selected threshold unchanged to both test sets, accepting scores strictly above it.

We report means and sample standard deviations across five seeds for trained models and a single rate for each released checkpoint. The 95\% percentile intervals use 1,000 bootstrap replicates. For paired comparisons, we resampled the same seed indices and probe subjects for both models, retaining all probes of each sampled subject. When comparing a trained model with a released checkpoint, we reused the released scores for every seed. Estimates condition on the frozen gallery and, for verification, the selected calibration thresholds. We compared each prototype head's native distance with the primary comparator using the same embeddings.

For the same-day control, we reused the five checkpoints selected per model within 97 epochs at 112 pixels, evaluating both galleries with \texttt{timm} 1.0.31, retaining calibration thresholds, and pairing bootstrap draws across galleries.

To examine performance by native face size, we grouped P-DESTRE test probes by the detected box's short side for ZACH-Linear, MobileFaceNet-0.25M, and EdgeFace-XXS. Every band used the full 80-entry gallery and original thresholds. Bands contributed 759, 880, and 1,656 mated comparisons per seed. We weighted the 73 shared identities equally to assess sensitivity to identity composition.

\subsection{Runtime and Memory Measurements}
\label{sec:profiling}
We profiled the six compact models (seed 3, 97-epoch budget) and three released PyTorch models. EfficientFaceV2S used TensorFlow and contributed recognition results only. We used eager FP32 in PyTorch 2.14.0 (TF32 disabled) on an Intel Xeon Gold 6248R and NVIDIA A100 80~GB PCIe (CUDA 13.0). Each configuration ran in a fresh process with one inter-op thread and 1, 4, or 8 intra-op threads on CPU. We report four CPU threads and four host threads on GPU.

We timed opening a prepared probe from a warm file cache, RGB decoding, resizing, embedding extraction/normalization, full gallery search, and returning the top index, including CUDA transfers and synchronization. Timing excludes process initialization, video ingest, detection, and tracking. Each cohort supplied 96 probes for eight warm-up and 60 timed calls per session. We report empirical wall-clock percentiles.

For encoder throughput, we timed device-resident resized inputs through normalized embeddings at batch sizes 1 and 16 over two consecutive $\geq$1-second intervals, synchronizing on GPU. We counted encoder parameters, serialized FP32 state (decimal MB), peak resident set size (RSS), and peak PyTorch CUDA allocation.

At 112 pixels, we repeated the seed-3 comparison of ZACH-Linear and EdgeFace-XXS in three fresh four-thread Xeon processes per model. With 80 references pre-encoded, each session comprised eight warm-up calls and two passes over the same 96 P-DESTRE probes (192 timed calls).

\section{Results}
\label{sec:results}

\begin{table*}[t]
\caption{Identification and verification (\%). For models trained from scratch, Rank-1 and EER give the five-seed mean $\pm$ sample standard deviation at the 97-epoch budget. Input size is in pixels per side and encoder parameter counts are in millions. Bold marks the best rate per block and test set.}
\label{tab:recognition}
\centering
\footnotesize
\setlength{\tabcolsep}{3.4pt}
\begin{tabular}{@{}lrr rrrr rrrr@{}}
\toprule
& & & \multicolumn{4}{c}{P-DESTRE cross-day test} & \multicolumn{4}{c}{DroneFace external test} \\
\cmidrule(lr){4-7}\cmidrule(l){8-11}
Model & Params (M) & Input & Rank-1 & Rank-5 & mAP & EER & Rank-1 & Rank-5 & mAP & EER \\
\midrule
ZACH-Linear & 0.248 & 224 & $2.44 \pm 0.34$ & 10.54 & 5.68 & $45.26 \pm 1.63$ & $20.16 \pm 5.76$ & 66.03 & 29.82 & $41.75 \pm 4.48$ \\
ZACH-EuclideanProto & 0.248 & 224 & $2.35 \pm 0.41$ & 10.32 & 5.57 & $45.54 \pm 1.24$ & $21.17 \pm 5.08$ & 60.59 & 30.18 & $44.82 \pm 2.57$ \\
hZACH-Poincar\'{e} & 0.248 & 224 & $2.31 \pm 0.73$ & 9.82 & 5.33 & $46.42 \pm 1.76$ & $19.52 \pm 2.15$ & 61.38 & 28.68 & $44.07 \pm 2.84$ \\
hZACH-Spherical & 0.248 & 224 & $\mathbf{2.73} \pm 0.74$ & 11.43 & 6.02 & $44.97 \pm 2.14$ & $20.75 \pm 4.87$ & 63.23 & 30.28 & $44.82 \pm 2.73$ \\
Patch-ABMIL & 0.092 & 224 & $1.98 \pm 0.36$ & 8.72 & 4.87 & $47.85 \pm 0.37$ & $10.69 \pm 1.57$ & 48.18 & 19.81 & $50.76 \pm 0.72$ \\
Compact-TransMIL & 0.258 & 224 & $2.66 \pm 0.71$ & \textbf{11.55} & \textbf{6.06} & $\mathbf{43.76} \pm 2.61$ & $\mathbf{25.25} \pm 4.17$ & \textbf{66.35} & \textbf{34.28} & $\mathbf{39.95} \pm 4.69$ \\
\midrule
EdgeFace-XXS & 1.245 & 112 & 8.74 & 21.91 & 12.73 & 40.27 & 62.17 & 92.96 & 68.84 & 24.26 \\
FaceLiVTv2-XS & 2.994 & 112 & 6.89 & 18.15 & 10.59 & 42.31 & 43.11 & 77.71 & 50.55 & 33.22 \\
EfficientFaceV2S & 33.680 & 112 & 17.94 & 32.78 & 22.19 & 35.96 & 74.93 & 94.72 & 79.06 & 21.99 \\
AdaFace-IR101 & 65.151 & 112 & \textbf{24.89} & \textbf{41.31} & \textbf{29.33} & \textbf{32.92} & \textbf{86.73} & \textbf{97.21} & \textbf{88.96} & \textbf{14.82} \\
\bottomrule
\end{tabular}
\end{table*}

\subsection{Recognition Across Capture Conditions}
Cross-day identification on P-DESTRE was difficult for all six models trained from scratch at 224 pixels. Their mean Rank-1 ranged from 1.98\% to 2.73\%, with hZACH-Spherical achieving the highest mean among the four models sharing the ZACH-ViT backbone (Table~\ref{tab:recognition}). Among these six models, Compact-TransMIL achieved the highest Rank-1 on DroneFace (25.25\%) and the lowest EER on both cohorts. Released EdgeFace-XXS reached 8.74\% and 62.17\% Rank-1 on P-DESTRE and DroneFace, respectively. EfficientFaceV2S reached 17.94\% and 74.93\%, and AdaFace-IR101 achieved the highest rates (24.89\% and 86.73\%).

\begin{table*}[t]
\caption{Training from random initialization at 112 pixels. Five-seed mean $\pm$ sample standard deviation (\%). Dim. gives embedding size. \(^{\dagger}\)Same checkpoint as at 47 epochs for each seed. Bold marks the best rate per budget and test set. Italics compare the two smaller models.}
\label{tab:training112}
\centering
\small
\setlength{\tabcolsep}{5.5pt}
\begin{tabular}{@{}rlrr rrrr@{}}
\toprule
& & & & \multicolumn{2}{c}{P-DESTRE cross-day test} & \multicolumn{2}{c}{DroneFace external test} \\
\cmidrule(lr){5-6}\cmidrule(l){7-8}
Budget (epochs) & Model & Encoder params & Dim. & Rank-1 & EER & Rank-1 & EER \\
\midrule
23 & ZACH-Linear & 248,192 & 64 & \(\mathit{2.22} \pm 0.10\) & \(\mathit{45.00} \pm 1.10\) & \(\mathit{16.10} \pm 4.52\) & \(48.23 \pm 0.68\) \\
23 & MobileFaceNet-0.25M & 248,112 & 64 & \(2.20 \pm 0.21\) & \(45.63 \pm 1.22\) & \(12.20 \pm 2.60\) & \(\mathit{47.49} \pm 2.29\) \\
23 & EdgeFace-XXS & 1,244,744 & 512 & \(\mathbf{4.13} \pm 0.46\) & \(\mathbf{40.76} \pm 0.87\) & \(\mathbf{19.93} \pm 2.76\) & \(\mathbf{43.55} \pm 0.96\) \\
\midrule
47 & ZACH-Linear & 248,192 & 64 & \(\mathit{2.38} \pm 0.40\) & \(\mathit{44.79} \pm 1.33\) & \(\mathit{16.98} \pm 4.59\) & \(\mathit{47.66} \pm 1.27\) \\
47 & MobileFaceNet-0.25M & 248,112 & 64 & \(2.34 \pm 0.46\) & \(45.75 \pm 0.95\) & \(11.72 \pm 1.87\) & \(47.83 \pm 1.61\) \\
47 & EdgeFace-XXS & 1,244,744 & 512 & \(\mathbf{3.90} \pm 0.56\) & \(\mathbf{40.58} \pm 0.54\) & \(\mathbf{19.09} \pm 2.08\) & \(\mathbf{43.41} \pm 1.04\) \\
\midrule
97 & ZACH-Linear\(^{\dagger}\) & 248,192 & 64 & \(\mathit{2.38} \pm 0.40\) & \(\mathit{44.79} \pm 1.33\) & \(\mathit{16.98} \pm 4.59\) & \(47.66 \pm 1.27\) \\
97 & MobileFaceNet-0.25M & 248,112 & 64 & \(2.26 \pm 0.50\) & \(45.32 \pm 0.75\) & \(12.16 \pm 1.54\) & \(\mathit{47.10} \pm 2.06\) \\
97 & EdgeFace-XXS\(^{\dagger}\) & 1,244,744 & 512 & \(\mathbf{3.90} \pm 0.56\) & \(\mathbf{40.58} \pm 0.54\) & \(\mathbf{19.09} \pm 2.08\) & \(\mathbf{43.41} \pm 1.04\) \\
\bottomrule
\end{tabular}
\end{table*}

\subsection{Training, Geometry and Budget}
\label{sec:trainingresults}
Table~\ref{tab:training112} compares ZACH-Linear and MobileFaceNet-0.25M. At the 23-, 47-, and 97-epoch budgets, the paired Rank-1 differences (ZACH-Linear minus MobileFaceNet, in percentage points with 95\% intervals) were 0.02 $[-0.81, 1.04]$, 0.04 $[-1.01, 1.16]$, and 0.12 $[-0.77, 1.15]$ on P-DESTRE, and 3.90 $[-5.85, 15.29]$, 5.26 $[-3.52, 15.32]$, and 4.82 $[-3.19, 13.80]$ on DroneFace. All intervals included zero.

On P-DESTRE at the 97-epoch budget, the larger EdgeFace-XXS encoder achieved higher Rank-1 than ZACH-Linear in all five seeds. The mean paired difference was 1.52 percentage points (95\% interval 0.21 to 2.82). On DroneFace, the difference was 2.11 points ($-8.20$ to 11.56). At the same precision, a 512-dimensional EdgeFace-XXS gallery embedding requires eight times the storage of a 64-dimensional embedding. Relative to training from scratch on the same crops, released EdgeFace-XXS achieved higher Rank-1 by 4.84 points on P-DESTRE and 43.08 points on DroneFace.

With the primary comparator, mean P-DESTRE Rank-1 across the four training heads spanned 2.31\% to 2.73\%. At 97 epochs, hZACH-Spherical exceeded ZACH-Linear by 0.29 points on P-DESTRE (95\% interval $-0.92$ to 1.61) and 0.59 points on DroneFace ($-13.15$ to 10.73). Native spherical scoring reproduced the P-DESTRE Rank-1 rate and gave 20.73\% versus 20.75\% on DroneFace. For unit-normalized features, both spherical geodesic distance and squared Euclidean distance in (\ref{eq:similarity}) rank pairs by the same inner product in exact arithmetic.

The Poincar\'{e} head mapped 81.73\% of P-DESTRE test probes and 80.54\% of DroneFace probes to radii $\geq 0.9999$ times the ball radius. Native Poincar\'{e} scoring reached 2.01\% Rank-1 on P-DESTRE and 18.74\% on DroneFace. The primary comparator reached 2.31\% and 19.52\%, respectively.

In the 224-pixel experiment, 17 of the 30 model-seed runs selected the same checkpoint at the 23- and 97-epoch budgets. All paired 95\% intervals for Rank-1 change included zero. In the common-input experiment, all 15 runs reached epoch 97. Mean final-epoch training-batch accuracy was 90.45\% for ZACH-Linear, 99.98\% for MobileFaceNet-0.25M, and 100.00\% for EdgeFace-XXS. These results compare encoders under one shared schedule. Within each ZACH-Linear or EdgeFace-XXS run, the 47- and 97-epoch budgets selected the same checkpoint (epoch 43 or earlier), yielding identical scores. MobileFaceNet-0.25M selected epochs 66 to 95.

\begin{table}[t]
\caption{Transferred thresholds targeting 1\% calibration FMR. Rates (\%) are five-seed means for trained models at 97 epochs. Daggers indicate common 112-pixel training. Bold marks minima per block and test set. Italics compare ZACH-Linear and MobileFaceNet-0.25M.}
\label{tab:verification}
\centering
\small
\setlength{\tabcolsep}{3.9pt}
\begin{tabular}{@{}l rr rr@{}}
\toprule
& \multicolumn{2}{c}{P-DESTRE test} & \multicolumn{2}{c}{DroneFace} \\
\cmidrule(lr){2-3}\cmidrule(l){4-5}
Model & FMR & FNMR & FMR & FNMR \\
\midrule
ZACH-Linear & \textbf{0.41} & 99.11 & 0.79 & 97.38 \\
ZACH-EuclideanProto & 0.73 & 98.68 & \textbf{0.49} & 98.33 \\
hZACH-Poincar\'{e} & 0.67 & 99.04 & 0.76 & 97.87 \\
hZACH-Spherical & 0.56 & 99.05 & 1.14 & 95.51 \\
Patch-ABMIL & 0.62 & 98.95 & 0.68 & 99.08 \\
Compact-TransMIL & 0.65 & \textbf{98.36} & 3.45 & \textbf{87.76} \\
\midrule
EdgeFace-XXS & 0.94 & 98.57 & \textbf{0.00} & 97.14 \\
FaceLiVTv2-XS & \textbf{0.54} & 99.21 & \textbf{0.00} & 99.63 \\
EfficientFaceV2S & 0.65 & 89.17 & \textbf{0.00} & 68.04 \\
AdaFace-IR101 & 0.78 & \textbf{83.88} & \textbf{0.00} & \textbf{57.18} \\
\midrule
ZACH-Linear $^{\dagger}$ & 1.29 & \textit{97.37} & 8.52 & \textbf{\textit{89.74}} \\
MobileFaceNet-0.25M $^{\dagger}$ & \textbf{\textit{1.21}} & 97.51 & \textbf{\textit{1.76}} & 97.07 \\
EdgeFace-XXS $^{\dagger}$ & 1.40 & \textbf{95.24} & 2.73 & 91.58 \\
\bottomrule
\end{tabular}
\end{table}

\begin{figure*}[t]
\centering
\includegraphics[width=.49\textwidth]{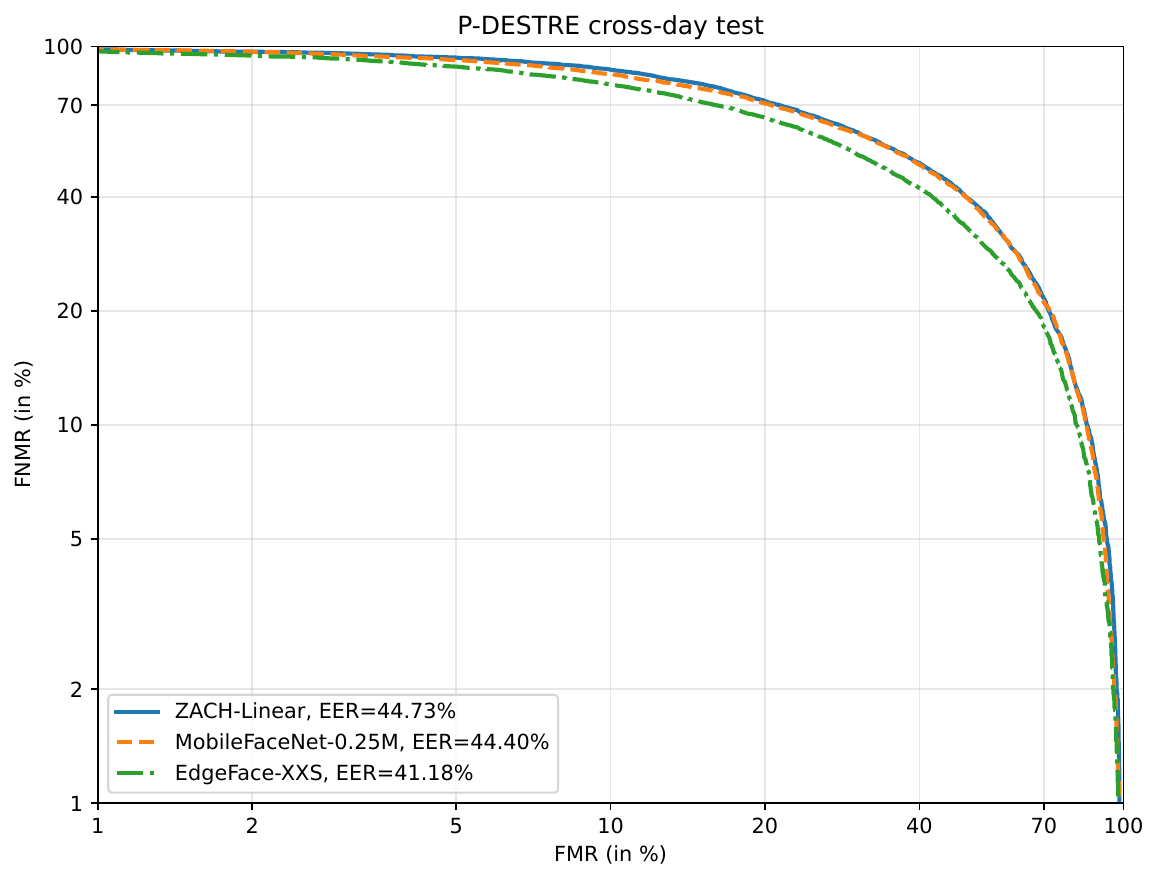}\hfill\includegraphics[width=.49\textwidth]{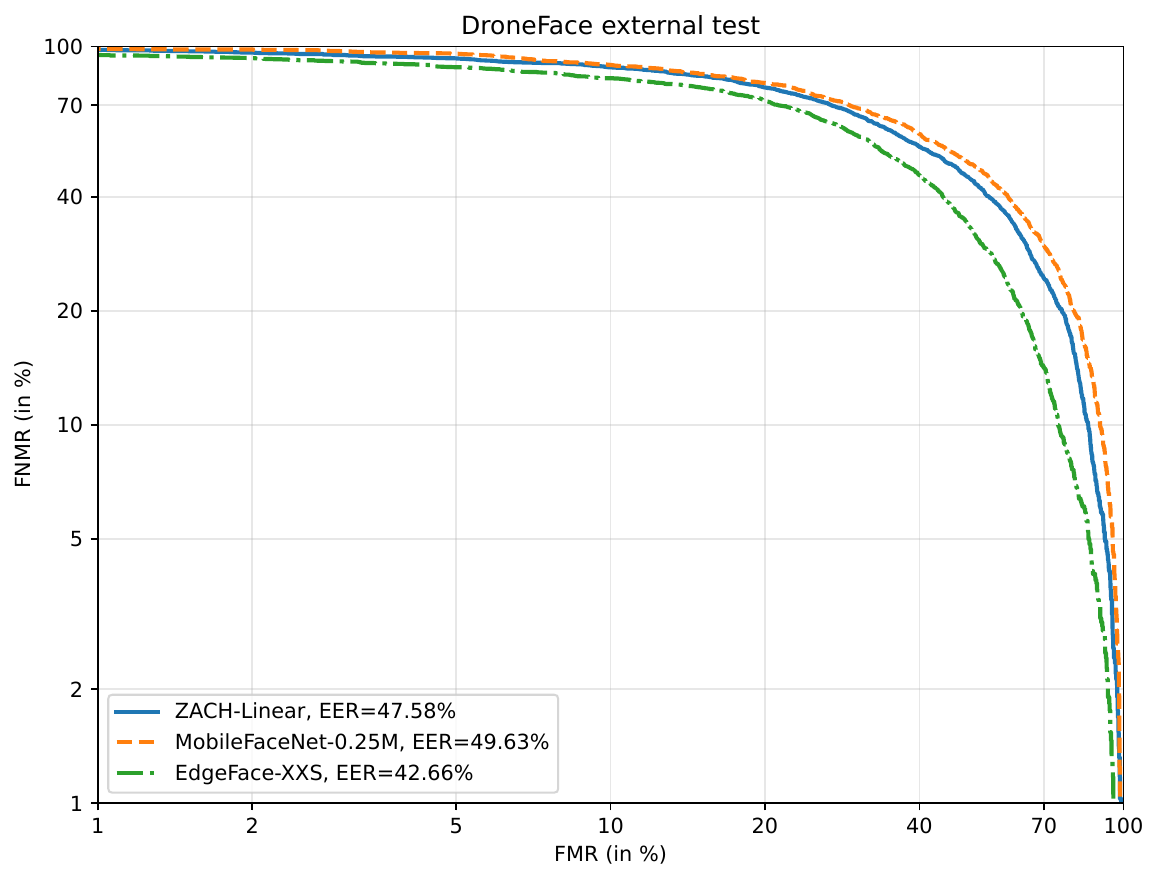}
\caption{Detection error trade-off curves for seed 3 at the 97-epoch budget. Both axes are logarithmic. Each legend gives the EER for the corresponding test set. Both panels display error rates from 1\% to 100\%. Table~\ref{tab:limits} reports five-seed results at fixed FMR limits.}
\label{fig:det}
\end{figure*}

\subsection{Transfer of Verification Thresholds}
\begin{table}[t]
\centering\footnotesize
\caption{FNMR (\%) at thresholds selected on each test curve, averaged over five seeds (112 pixels, 97-epoch budget). Bold marks minima per test set and FMR limit. Italics compare the two smaller models.}
\label{tab:limits}
\begin{tabular}{llrrr}\toprule
Test set & Encoder & 0.1\% & 1\% & 10\% \\ \midrule
P-DESTRE & ZACH-Linear & 99.84 & 98.13 & 84.93 \\
P-DESTRE & MobileFaceNet-0.25M & \textit{99.76} & \textit{97.93} & \textit{84.35} \\
P-DESTRE & EdgeFace-XXS & \textbf{99.53} & \textbf{96.45} & \textbf{77.87} \\
DroneFace & ZACH-Linear & \textit{99.62} & 98.58 & 88.09 \\
DroneFace & MobileFaceNet-0.25M & 99.84 & \textit{98.14} & \textit{86.28} \\
DroneFace & EdgeFace-XXS & \textbf{98.59} & \textbf{95.04} & \textbf{81.20} \\
\bottomrule\end{tabular}
\end{table}

Table~\ref{tab:limits} reports FNMR using thresholds selected separately on each test curve at the three FMR limits. The following comparisons use thresholds selected on P-DESTRE calibration. Thresholds targeting 1\% FMR on calibration rejected most mated comparisons on the held-out day (Table~\ref{tab:verification}). The six 224-pixel scratch-trained configurations yielded realized FMRs of 0.41\% to 0.73\% and FNMRs of 98.36\% to 99.11\%. In the 112-pixel experiment, ZACH-Linear and EdgeFace-XXS gave FMRs of 1.29\% and 1.40\% and FNMRs of 97.37\% and 95.24\%. MobileFaceNet-0.25M gave 1.21\% FMR and 97.51\% FNMR. The paired FNMR difference of EdgeFace-XXS relative to ZACH-Linear was $-2.12$ points (95\% interval $-4.18$ to 0.09). Released AdaFace-IR101 yielded 0.78\% FMR and 83.88\% FNMR.

Each of the four released models produced zero false matches in 13,640 non-mated DroneFace comparisons. For independent trials, the rule of three gives an approximate 95\% upper limit of $3/13{,}640 \approx 0.022\%$. However, reusing probes and references from 11 subjects precludes interpreting this as a strict confidence bound for DroneFace. Using seed-specific transferred thresholds, MobileFaceNet-0.25M yielded 1.76\% FMR and 97.07\% FNMR, while ZACH-Linear yielded 8.52\% FMR and 89.74\% FNMR. Their realized FMRs differed by a factor of 4.8. Across the same probes and seeds, MobileFaceNet-0.25M reduced FMR by 6.76 points (95\% interval 1.81 to 12.44) and increased FNMR by 7.33 points (1.03 to 16.53). Scratch-trained EdgeFace-XXS yielded 2.73\% FMR and 91.58\% FNMR. Fig.~\ref{fig:det} shows the seed-3 test DET curves.

Notably, released EdgeFace-XXS ranked the correct DroneFace identity first for 62.17\% of probes, yet rejected 97.14\% of mated comparisons at the transferred threshold. EfficientFaceV2S yielded 68.04\% FNMR on DroneFace and 89.17\% on P-DESTRE.

\begin{table}[t]
\caption{EdgeFace-XXS initialization comparison at the 97-epoch budget. Rates are percentages. Trained columns give mean $\pm$ sample standard deviation across five seeds. Each run transfers its own threshold targeting 1\% FMR on P-DESTRE calibration. Bold indicates the best displayed value across training regimes for each measure.}
\label{tab:initialization}
\centering
\small
\setlength{\tabcolsep}{5pt}
\begin{tabular}{@{}lrrr@{}}
\toprule
Measure & Released & Scratch & Fine-tuned \\
\midrule
\multicolumn{4}{@{}l}{P-DESTRE cross-day test} \\
Rank-1 & 8.74 & \(3.90 \pm 0.56\) & \(\mathbf{10.19} \pm 2.42\) \\
FMR & 0.94 & \(1.40 \pm 0.29\) & \(\mathbf{0.79} \pm 0.29\) \\
FNMR & 98.57 & \(95.24 \pm 1.15\) & \(\mathbf{92.93} \pm 2.54\) \\
\midrule
\multicolumn{4}{@{}l}{DroneFace external test} \\
Rank-1 & \textbf{62.17} & \(19.09 \pm 2.08\) & \(34.00 \pm 5.95\) \\
FMR & \textbf{0.00} & \(2.73 \pm 0.78\) & \(2.08 \pm 1.44\) \\
FNMR & 97.14 & \(91.58 \pm 1.56\) & \(\mathbf{88.62} \pm 4.89\) \\
\bottomrule
\end{tabular}
\end{table}

\subsection{Fine-Tuning From Released Weights}
Relative to scratch training, fine-tuning increased Rank-1 in all five seeds on both cohorts, by a mean of 6.29 points on P-DESTRE (95\% interval 2.88 to 11.14) and 14.91 points on DroneFace (6.29 to 24.34). Relative to the unadapted release, differences were 1.44 points ($-2.37$ to 6.23) and $-28.17$ points ($-46.85$ to $-9.60$). The P-DESTRE interval includes zero, leaving the Rank-1 gain over the release unresolved. Each fine-tuning run selected the same checkpoint at all three budgets (epochs 4, 4, 3, 7, and 10 for seeds 3, 5, 7, 11, and 13).

At transferred thresholds, fine-tuning reduced P-DESTRE FNMR by 5.64 points relative to the unadapted release (95\% interval for the reduction 2.46 to 9.36) at a realized FMR of 0.79\%. On DroneFace, the adapted model accepted more mated and non-mated comparisons. The realized FMR rose from 0.00\% to 2.08\% and FNMR fell from 97.14\% to 88.62\% (Table~\ref{tab:initialization}).

\begin{figure*}[t]
\centering
\includegraphics[width=\textwidth]{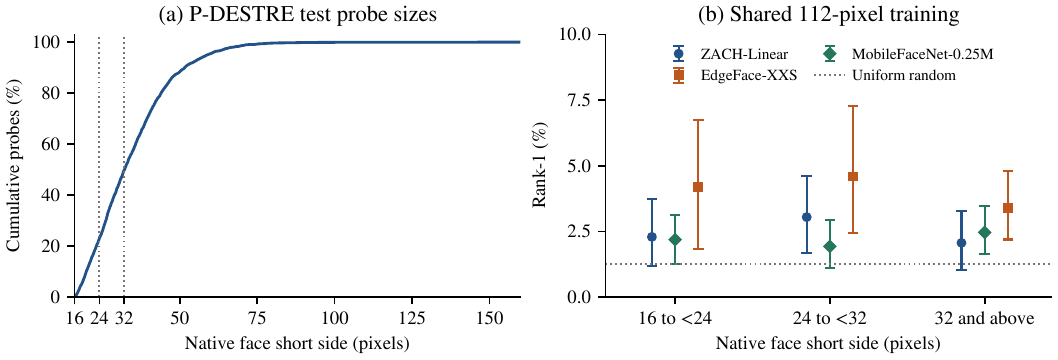}
\caption{P-DESTRE native face size before adding the margin and mean Rank-1 across five seeds at 112 pixels. Bars give 95\% intervals from resampling probe identities and seeds with the gallery fixed.}
\label{fig:facesize}
\end{figure*}

\begin{table*}[t]
\caption{P-DESTRE by native face size. Five-seed means (\%) at 112 pixels and the 97-epoch budget, using the full gallery and thresholds targeting 1\% calibration FMR. Bold marks the best rate per band. Italics compare the two smaller models.}
\label{tab:facesize}
\centering
\footnotesize
\setlength{\tabcolsep}{5pt}
\begin{tabular}{@{}lr rrr rrr rrr@{}}
\toprule
& & \multicolumn{3}{c}{ZACH-Linear} & \multicolumn{3}{c}{MobileFaceNet-0.25M} & \multicolumn{3}{c}{EdgeFace-XXS} \\
\cmidrule(lr){3-5}\cmidrule(lr){6-8}\cmidrule(l){9-11}
Short side (pixels) & Probes & Rank-1 & FMR & FNMR & Rank-1 & FMR & FNMR & Rank-1 & FMR & FNMR \\
\midrule
$[16,24)$ & 759 & \textit{2.29} & 1.42 & 97.00 & 2.19 & \textbf{\textit{1.37}} & \textit{96.68} & \textbf{4.19} & 1.43 & \textbf{95.49} \\
$[24,32)$ & 880 & \textit{3.05} & 1.33 & \textit{96.80} & 1.93 & \textbf{\textit{1.29}} & 97.98 & \textbf{4.59} & 1.43 & \textbf{93.98} \\
$\geq 32$ & 1,656 & 2.07 & 1.22 & 97.84 & \textit{2.46} & \textbf{\textit{1.09}} & \textit{97.64} & \textbf{3.39} & 1.36 & \textbf{95.80} \\
\bottomrule
\end{tabular}
\end{table*}

\subsection{Recognition by Native Face Size}
The face-size band with the highest mean Rank-1 varied by encoder (Fig.~\ref{fig:facesize}, Table~\ref{tab:facesize}). ZACH-Linear and EdgeFace-XXS achieved their highest means from 24 to under 32 pixels. MobileFaceNet-0.25M reached its highest mean (2.46\%) in the $\geq 32$ pixel band. Within each band, paired intervals for comparisons with ZACH-Linear included zero. Giving equal weight to the 73 shared identities yielded largest-minus-middle Rank-1 differences of $-0.10$ points for ZACH-Linear (95\% interval $-1.21$ to 1.30), 0.61 for MobileFaceNet-0.25M ($-0.28$ to 1.66), and $-0.20$ for EdgeFace-XXS ($-2.32$ to 1.53).

The three bands share the probe date but draw from different recording mixes. Native short side varies with capture geometry, framing, pose, and crop selection. Identity-weighted intervals included zero, and mean Rank-1 stayed below 5\% for each encoder in every band.

\begin{table*}[!t]
\caption{P-DESTRE control with the same 2,310 probes and 80 gallery subjects. Rates are five-seed means (\%). FMR and FNMR use thresholds calibrated to 1\% FMR. The Rank-1 difference is same-day minus cross-day in percentage points with a paired 95\% interval. Bold marks the best rate per column and italics the better of the two 0.25M parameter models.}
\label{tab:sameday}
\centering
\small
\setlength{\tabcolsep}{5pt}
\begin{tabular}{@{}lrrrrrrrrr@{}}
\toprule
& \multicolumn{4}{c}{Cross-day (12 November gallery)} & \multicolumn{4}{c}{Same-day (13 November gallery)} & Rank-1 \\
\cmidrule(lr){2-5}\cmidrule(lr){6-9}
Model & Rank-1 & EER & FMR & FNMR & Rank-1 & EER & FMR & FNMR & difference [95\% CI] \\
\midrule
ZACH-Linear & \textit{2.27} & \textit{44.61} & 1.34 & \textit{97.00} & 3.04 & 45.30 & \textit{1.79} & 94.61 & \(0.77~[-0.71, 2.39]\) \\
MobileFaceNet-0.25M & 2.15 & 45.05 & \textbf{\textit{1.21}} & 97.58 & \textit{3.39} & \textit{44.20} & 2.32 & \textit{92.62} & \(1.24~[-0.11, 2.90]\) \\
EdgeFace-XXS & \textbf{3.62} & \textbf{40.65} & 1.42 & \textbf{95.33} & \textbf{6.60} & \textbf{38.75} & \textbf{1.76} & \textbf{91.09} & \(2.98~[0.11, 6.44]\) \\
\bottomrule
\end{tabular}
\end{table*}

\subsection{Same-Day and Cross-Day Recognition}
Table~\ref{tab:sameday} uses the same 2,310 probes for both galleries (a subset of the 3,295 in Table~\ref{tab:training112}). Same-day enrollment raised mean Rank-1 by 0.77 points for ZACH-Linear, 1.24 for MobileFaceNet-0.25M, and 2.98 for EdgeFace-XXS. Only the EdgeFace-XXS interval excluded zero. For ZACH-Linear, the Rank-1 gain coincided with an EER increase from 44.61\% to 45.30\% (EER increased in three seeds, decreased in two). At transferred thresholds, all three models accepted more mated and non-mated comparisons.

\begin{table}[!t]
\caption{Batch-one crop-to-match timing at a common input of 112 pixels on four Xeon intra-op threads. Both encoders use the seed-3 scratch checkpoints from the 97-epoch budget. Percentiles give session medians, and RSS gives the maximum across three sessions per model. Bold marks the lower scalar value or the narrower observed session range.}
\label{tab:runtime112}
\centering
\footnotesize
\setlength{\tabcolsep}{5pt}
\begin{tabular}{@{}lrr@{}}
\toprule
Measure & ZACH-Linear & EdgeFace-XXS \\
\midrule
\(p50\) (ms) & \textbf{3.86} & 14.05 \\
\(p95\) (ms) & 21.62 & \textbf{21.24} \\
Session \(p95\) range (ms) & \textbf{16.92 to 22.02} & 16.06 to 54.66 \\
Peak worker RSS (MiB) & \textbf{691.62} & 725.17 \\
State (MB) & \textbf{1.00} & 5.03 \\
\bottomrule
\end{tabular}
\end{table}

\begin{table*}[t]
\caption{Exploratory P-DESTRE profiles, one session per model with the inputs in Table~\ref{tab:recognition}. Batch-one latency includes gallery search. Batch-16 throughput covers device-resident encoding. Bold marks the best value per block.}
\label{tab:runtime}
\centering
\small
\setlength{\tabcolsep}{5.3pt}
\begin{tabular}{@{}l r rr rr rr@{}}
\toprule
& & \multicolumn{2}{c}{Crop-to-match p95 (ms)} & \multicolumn{2}{c}{Peak memory (MiB)} & \multicolumn{2}{c}{Encoder (images/s)} \\
\cmidrule(lr){3-4}\cmidrule(lr){5-6}\cmidrule(l){7-8}
Model & State (MB) & Xeon & A100 & Host RSS\(^*\) & CUDA alloc.\(^*\) & Xeon & A100 \\
\midrule
ZACH-Linear & 1.00 & 6.09 & 17.20 & \textbf{667} & 36.4 & 189 & \textbf{3,799} \\
ZACH-EuclideanProto & 1.00 & 7.35 & 14.71 & 689 & 36.4 & 208 & 3,696 \\
hZACH-Poincar\'{e} & 1.00 & 9.32 & 18.17 & 669 & 36.4 & 204 & 3,086 \\
hZACH-Spherical & 1.00 & 6.44 & 16.49 & 682 & 36.4 & 169 & 2,489 \\
Patch-ABMIL & \textbf{0.37} & \textbf{3.15} & \textbf{8.57} & 677 & \textbf{34.1} & \textbf{848} & 3,305 \\
Compact-TransMIL & 1.04 & 7.59 & 21.79 & 685 & 36.2 & 188 & 3,632 \\
\midrule
EdgeFace-XXS & \textbf{5.04}\(^{\dagger}\) & \textbf{18.83} & \textbf{31.80} & 723 & \textbf{37.9} & \textbf{324} & \textbf{1,340} \\
FaceLiVTv2-XS & 12.32 & 34.13 & 62.87 & \textbf{721} & 44.6 & 171 & 730 \\
AdaFace-IR101 & 261.19 & 630.18 & 51.11 & 1014 & 309.4 & 5 & 254 \\
\bottomrule
\end{tabular}
\par\smallskip
\parbox{.96\textwidth}{\footnotesize\(^*\) Host RSS and CUDA allocation are the process and allocator peaks in the corresponding crop-to-match cases. \(^{\dagger}\) The released EdgeFace-XXS state dictionary serialized to 5,038,399 bytes. Table~\ref{tab:runtime112} reports 5,027,199 bytes for the extracted scratch checkpoint. Both encoders have 1,244,744 trainable parameters.}
\end{table*}

\begin{figure*}[t]
\centering
\includegraphics[width=\textwidth]{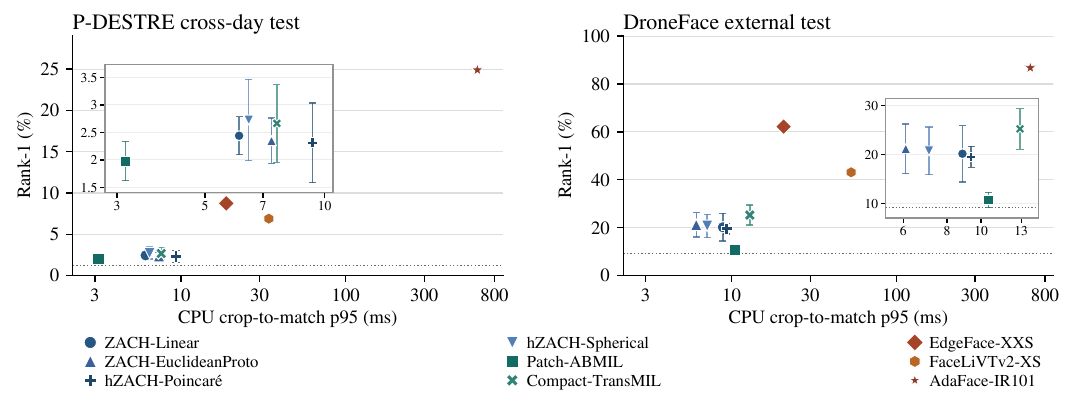}
\caption{Rank-1 and batch-one crop-to-match \(p95\) on four Xeon threads for the nine configurations in Table~\ref{tab:runtime}. These exploratory single-session profiles use 224-pixel inputs for scratch models and 112-pixel inputs for released models. Insets magnify the scratch models. Bars show one standard deviation over training seeds. Dotted lines give the uniform-rank expectation.}
\label{fig:tradeoff}
\end{figure*}

\subsection{Latency, Throughput and Footprint}
At 112 pixels on Xeon, ZACH-Linear and EdgeFace-XXS occupied 1.00 and 5.03~MB, with median session $p50$ values of 3.86 and 14.05~ms, respectively (Table~\ref{tab:runtime112}). Median session $p95$ values were 21.62 and 21.24~ms, with spans of 5.1 and 38.6~ms across three sessions.

The ZACH-Linear $p95$ of 6.09~ms in Table~\ref{tab:runtime} comes from one 60-call session at 224 pixels. The 21.62~ms value in Table~\ref{tab:runtime112} is the median of three 192-call sessions with the independently trained 112-pixel checkpoint. Because input size and timing protocol changed together, these measurements cannot isolate the effect of resolution alone. We use the three-session experiment for the common-input comparison.

Under original input conventions (Table~\ref{tab:runtime} and Fig.~\ref{fig:tradeoff}), the 224-pixel hZACH-Spherical model had a crop-to-match $p95$ of 6.44~ms on Xeon and 16.49~ms on A100. With preloaded inputs at batch 16, the same encoder processed 169 and 2,489 images/s, respectively. Released EdgeFace-XXS processed 324 images/s on Xeon in that device-resident workload.

\section{Discussion and Conclusions}
\label{sec:discussion}

\subsection{Supervision and Capture Conditions}
ZACH-ViT originated in low-data medical imaging~\cite{angelakis2026zachvit,angelakis2026hzachvit}. When trained on the same aerial crops, ZACH-Linear and the scaled face recognition model MobileFaceNet-0.25M~\cite{chen2018mobilefacenets} achieved similar cross-day Rank-1 rates on P-DESTRE at the 97-epoch budget (2.38\% and 2.26\%). On the common subset of 2,310 probes, their ordering reversed when we changed galleries. ZACH-Linear led by 0.12 percentage points across days and MobileFaceNet-0.25M by 0.35 points within the same day.

Regarding the hZACH-ViT spherical head, both comparators order embeddings by angle in exact arithmetic. Conversely, near-boundary concentration in the Poincar\'{e} head corresponded to a lower Rank-1 under native scoring relative to the primary comparator, specific to the implemented maps and curvature settings~\cite{angelakis2026curvature}.

The most pronounced Rank-1 differences emerged across varying training regimes at a fixed EdgeFace-XXS architecture. The published EdgeFace recipe combines external WebFace subsets and augmentation~\cite{george2024edgeface} with CosFace loss~\cite{wang2018cosface}. Our scratch runs used 82 P-DESTRE identities and cross-entropy, meaning training data, loss, optimization, and software versions vary across regimes.

We evaluated fine-tuned checkpoints and the unadapted release in the same environment. Adaptation reduced cross-day FNMR at transferred thresholds but lowered DroneFace Rank-1. On DroneFace, the adapted model accepted more mated and non-mated comparisons, meaning its lower FNMR came at the cost of a higher realized FMR. This shift illustrates how a threshold calibrated in one capture domain establishes a fundamentally different operating point in another.

Crucially, even with same-day enrollment, the two smaller encoders successfully identified fewer than four out of every hundred probes at Rank-1. This indicates that recognition difficulty persists even across separate recordings within a single day. Prior work on BRIAR demonstrated that resolution and camera distance strongly predict multimodal recognition performance~\cite{bolme2024briar}. In our P-DESTRE evaluation, only 33.07\% of annotation targets yielded viable candidate crops, and cross-day Rank-1 did not increase consistently with native face size among retained crops. Furthermore, resizing identical crops to 224 or 112 pixels yielded highly similar Rank-1 rates for ZACH-Linear (2.44\% and 2.38\%) across runs with different pixel scaling.

\subsection{Resource Costs Relevant to Deployment}
On Xeon at 112 pixels, the fivefold difference in serialized state corresponded to about 34~MiB in peak worker RSS, encompassing the interpreter, tensor libraries, model weights, and intermediate allocations. Median session $p95$ values were within 0.38~ms, indicating that the latency benefit depends heavily on which part of the distribution the specific workload must satisfy.

A probe can rank its mated reference first and still score below a transferred verification threshold. On DroneFace at 97 epochs, the Rank-1 intervals for ZACH-Linear and MobileFaceNet-0.25M included the 9.09\% uniform-rank expectation. Their differing realized FMRs and FNMRs describe transfer from a common calibration target. Practical deployment requires representative target-domain comparisons and timing on the intended device, accounting for image handling and gallery search.

\subsection{Limitations}
The same-day control changed the reference images, enrollment date, and selection procedure. We visually checked the 12 November gallery, whereas the 13 November gallery was selected automatically. The median short side of the reference boxes was 31.3 and 34.2 pixels, respectively. We therefore cannot isolate the effect of acquisition day. The intervals account for variation across seeds and probe subjects with each gallery fixed. On DroneFace, session dates are unknown and each of the 11 subjects contributes 124 probes. Changing all Rank-1 outcomes for one subject could shift the overall rate by 9.09 percentage points.

We compared the two smaller encoders under a single, shared training schedule. Whether an alternative learning rate or extended schedule would improve the fit of ZACH-Linear and its cross-day Rank-1 remains an open question. Additionally, for the released models, any potential overlap between their original training corpora and our test identities is unknown.

Our single-session profiling covered one Xeon CPU and one A100 GPU, and we repeated the 112-pixel comparison exclusively on the Xeon. CPU package energy counters were inaccessible during profiling. A full UAV evaluation would measure onboard latency, memory, and energy consumption, including video decoding, detection, and tracking, and account for failures to acquire.

Finally, the notably low cross-day identification rates highlight the inherent risk of assigning an incorrect identity in real-world surveillance scenarios. The P-DESTRE provider reports that participation in the original data collection was voluntary~\cite{pdestreaccess}. We utilized existing data from both providers strictly for offline evaluation, confined entirely to the supplied identity labels.

\subsection{Conclusions}
With approximately 0.25 million parameters each, ZACH-Linear and the face-specific MobileFaceNet-0.25M achieved similar cross-day Rank-1 rates. Both remained below 4\% even with same-day enrollment. At 224 pixels, cross-day Rank-1 remained below 3\% for all four training heads, including the hyperbolic and spherical heads of hZACH-ViT. Rank-1 varied most when we changed the training regime while keeping the EdgeFace-XXS architecture fixed. Fine-tuning reduced cross-day FNMR but lowered DroneFace Rank-1 relative to the released weights. On a Xeon CPU, ZACH-Linear required less storage and had lower median latency from crop decoding through gallery search, with similar median session $p95$.

\appendices
\section{MobileFaceNet-0.25M and Software Configuration}
\label{app:mobilefacenet}
For \(112\times112\) RGB input, the stem uses a 32-channel \(3\times3\) convolution (stride 2) and a \(3\times3\) depthwise convolution (stride 1). The five bottleneck stages have output widths \((32,60,60,60,60)\), block counts \((5,1,6,1,2)\), expansion factors \((2,4,2,4,2)\), and first-block strides \((2,2,1,2,1)\). Each block expands with a pointwise convolution, applies a depthwise \(3\times3\) convolution, and projects linearly. Later blocks use unit stride. Skip connections require unit stride and equal widths. A pointwise layer expands to 248 channels before a global \(7\times7\) depthwise convolution and linear projection to 64 features for the training classifier. All convolutions use batch normalization and omit bias. Nonlinear layers use channelwise PReLU. Only \(3\times3\) kernels use padding (one pixel).

\begin{table}[!h]
\caption{Software for training and evaluation (Python 3.10.21). CUDA denotes the PyTorch build. The 112-pixel ZACH-Linear and EdgeFace-XXS training runs used Linux 6.8.0-147-generic. MobileFaceNet did not use \texttt{timm}. EfficientFaceV2S used TensorFlow 2.15.1.}
\label{tab:environments}
\centering
\footnotesize
\setlength{\tabcolsep}{3pt}
\begin{tabular}{@{}lccc@{}}
\toprule
Experiment & PyTorch & timm & CUDA \\
\midrule
224 px training, 112 px PyTorch references & 2.14.0 & 0.6.12 & 13.0 \\
112 px ZACH-Linear and EdgeFace-XXS & 2.14.0 & 0.6.12 & 13.0 \\
112 px MobileFaceNet-0.25M & 2.14.0 & N/A & 13.0 \\
EdgeFace-XXS adaptation and control & 2.14.0 & 1.0.31 & 13.0 \\
Same-day control, both galleries & 2.14.0 & 1.0.31 & 13.0 \\
\bottomrule
\end{tabular}
\end{table}

\section*{Data and Code Availability}
\begingroup\interlinepenalty=10000
P-DESTRE and DroneFace are available from their providers~\cite{pdestreaccess,hsu2017droneface}. Upon acceptance, we plan to deposit the reproducibility package on Zenodo. It contains the training, evaluation, and profiling notebooks, manifest checksums, and reference results, including the same-day control. Frozen split assignments are available from the corresponding author on request, subject to the providers' terms.
\endgroup

\bibliographystyle{IEEEtran}
\bibliography{references}

\end{document}